\documentclass[conference]{IEEEtran}
\IEEEoverridecommandlockouts

\usepackage{cite}
\usepackage{amsmath,amssymb,amsfonts}
\usepackage{algorithmic}
\usepackage{graphicx}
\usepackage{textcomp}
\usepackage{xcolor}
\usepackage{multirow}
\usepackage{placeins}

\usepackage{fancyhdr}

\usepackage[utf8]{inputenc}
\usepackage{hyperref} 

\usepackage{multirow} 
\usepackage{booktabs}

\usepackage{cite}
\usepackage{amsmath,amssymb,amsfonts}
\usepackage{algorithmic}
\usepackage{graphicx}
\usepackage{textcomp}
\usepackage{xcolor}
\usepackage{tcolorbox}
\usepackage{titlesec}
\usepackage{array}
\usepackage{amssymb}
\usepackage[dvipsnames]{xcolor}
\usepackage{booktabs}
\usepackage{tabularx}
\usepackage{tabulary}               \usepackage{rotating}
\usepackage{float}

\usepackage{array}

\usepackage{booktabs}
\usepackage{makecell}
\usepackage{eso-pic}

\newcommand{\arxivnotices}{%
  \AddToShipoutPictureBG*{%
    \AtPageUpperLeft{%
      \put(\LenToUnit{0.5in},\LenToUnit{-0.4in}){%
        \parbox{\dimexpr\paperwidth-1in\relax}{\footnotesize\centering
          This paper is accepted at the 2026 IEEE International Conference
          on Big Data (IEEE BigData 2026).}%
      }%
    }%
    \AtPageLowerLeft{%
      \put(\LenToUnit{0.5in},\LenToUnit{0.25in}){%
        \parbox{\dimexpr\paperwidth-1in\relax}{\scriptsize\centering
          \copyright~2026 IEEE. Personal use of this material is permitted.
          Permission from IEEE must be obtained for all other uses, including
          reprinting/republishing this material for advertising or promotional
          purposes, collecting new collected works for resale or redistribution
          to servers or lists, or reuse of any copyrighted component of this
          work in other works.}%
      }%
    }%
  }%
}
\newcommand{\ignore}[1]{}

\newcommand{\linebreakand}{%
  \begin{@IEEEauthorhalign}
  \hfill\mbox{}\par
  \mbox{}\hfill\end{@IEEEauthorhalign}
}

\def\BibTeX{{\rm B\kern-.05em{\sc i\kern-.025em b}\kern-.08em
    T\kern-.1667em\lower.7ex\hbox{E}\kern-.125emX}}
\renewcommand{\thesection}{\arabic{section}}
\renewcommand{\thesubsection}{\thesection.\arabic{subsection}}
\titleformat{\section}
  {\normalfont\Large\bfseries}
  {\thesection}
  {1em}
  {}
\titleformat{\subsection}
  {\normalfont\large\bfseries}
  {\thesubsection}
  {1em}
  {}
\begin{document}

\title{SMSPsych: Automated Multi-Label Mapping of Psychological Techniques and Factors in SMS Texts 

}

\author{\IEEEauthorblockN{Seyed Mohammad Sanjari}
\IEEEauthorblockA{\textit{Department of Computer Science} \\
\textit{Tennessee Tech University}\\
Cookeville, TN, USA\\
ssanjarip42@tntech.edu}
\and
\IEEEauthorblockN{Mir Mehedi A. Pritom}
\IEEEauthorblockA{\textit{Department of Computer Science} \\
\textit{Tennessee Tech University}\\
Cookeville, TN, USA\\
mpritom@tntech.edu}
\and
\IEEEauthorblockN{Cori Faklaris}
\IEEEauthorblockA{\textit{Department of Human-Centered Computing} \\
\textit{University of North Carolina at Charlotte}\\
Charlotte, NC, USA\\
cfaklari@charlotte.edu}
}

\maketitle
\arxivnotices
\begin{abstract}
Smishing (SMS phishing) is a growing fraudulent threat that relies more on exploiting users' cognitive vulnerabilities rather than technical vulnerabilities. However, most existing defenses tackle this problem as binary classifiers (benign or malicious) that act on message textual and technical features, which lack cognitive or psychological context. In this paper, we frame smishing analysis as a problem of understanding attackers' psychological techniques (PTs) employed within the message to exploit certain user cognitive or psychological factors (PFs). Another major challenge in reliable PF/PT mapping is the absence of ground-truth dataset. To address these challenges, we propose \emph{SMSPsych}, an automated method that takes in any raw SMS text message as input and maps it to corresponding PT and PF labels. We use three proprietary frontier LLMs (Claude, GPT, and Grok) only to propose candidate labels that are finalized through human review. We then evaluate eleven configurations of substantially smaller mapping models on a
corpus of $2{,}110$ labeled (\textit{smishing} and \textit{benign}) SMS messages, including five generative models (with 3.8B-9B parameters)  under zero-shot prompting and low-rank fine-tuning, and a fine-tuned 110M-parameter encoder. It is important to note that smishing detection and evaluating their accuracy are outside the scope of this paper. Overall, our results show that compact models can support multi-label mapping of SMSes to PT and PF labels.

\end{abstract}


\vspace{-2mm}
\section{Introduction}
\label{sec:intro}

The rapid growth of SMS phishing (smishing) poses significant cybersecurity and consumer protection challenges. According to the U.S. Federal Trade Commission (FTC), financial losses from text-message scams rose from approximately \$86 million in 2020 to nearly \$639 million in 2025, an increase of over 643\% \cite{FTC_report_2026}. Despite growing security awareness, users continue to click malicious links and disclose sensitive information in response to smishing messages \cite{lutfor_23_codaspy_users_smished,sarno2024gets_users}. Smishing like any other social engineering attacks, exploits psychological processes \cite{longtchi2024internet}, using urgency, fear, authority, scarcity, trust, curiosity, reciprocity, and financial incentives to influence user behavior and discourage critical evaluation.

This human-centered threat calls for defenses beyond binary classification (i.e., \textit{benign} vs. \textit{malicious}), which provides limited insight into why a message is dangerous. Explaining the underlying manipulation may help users recognize similar threats, as prior research suggests that explanatory security warnings improve user understanding, trust, and compliance \cite{desolda2023explanations}. Drawing on social-engineering and persuasion literature \cite{cialdini2006influence,longtchi2024internet}, we characterize these manipulations through two complementary constructs. A \emph{Psychological Technique (PT)} represents an attacker-side strategy embedded in a message, such as impersonation, pretexting, authority, urgency, or scarcity. A \emph{Psychological Factor (PF)} represents a recipient-side susceptibility or tendency targeted by the message, such as trust, fear, greed, curiosity, obedience, or risk aversion \cite{longtchi2024internet}. Together, PTs and PFs connect message content with psychological mechanisms, supporting explainable detection, user education, and targeted security interventions.

However, automated PT/PF mapping faces two key challenges. First, unlike phishing legitimacy, which can often be externally verified, psychological labels lack objective ground truth and depend on subjective interpretation. Expert disagreement and costly annotation further complicate the creation of consistently labeled datasets \cite{snow2008cheap}. Second, prediction errors have asymmetric consequences: unsupported labels introduce misleading explanations, whereas omitted labels yield incomplete characterizations. Thus, precision is particularly important for trustworthy explanations. Motivated by these challenges and prior research \cite{gilardi2023chatgpt}, we investigate whether compact language models can reliably map PTs and PFs from SMS messages while prioritizing precision under uncertain ground truth.

This paper makes the following \textbf{major contributions}:

\begin{itemize}
    \item We operationalize a social-engineering taxonomy that jointly captures attacker-side \emph{Psychological Techniques (PTs)} and recipient-side \emph{Psychological Factors (PFs)} in SMS messages.

    \item We develop a corpus of 2,110 SMS messages curated from existing datasets and annotated with PT/PF labels through an LLM-assisted workflow with expert human verification. We also analyze manipulation patterns across benign and smishing messages.

    \item We evaluate eleven compact-model configurations, including five generative language models under zero-shot prompting and LoRA adaptation, and a fine-tuned 110M-parameter encoder model.

    \item We propose the \emph{Safe Prediction Rate (SPR)}, a message-level metric measuring whether complete predicted label sets are supported by reference annotations under configurable agreement thresholds (50\%--100\%).

    \item We demonstrate the feasibility and limitations of automated PT/PF mapping, examining the potential for high-precision psychological labeling with reduced human effort.
\end{itemize}

\noindent\textbf{Reproducibility.}
Our annotated corpus, taxonomy definitions, candidate-generation prompts, human-review interface, and complete results are publicly available at \url{https://github.com/varnicm/SMSPsych/}.

\noindent\textbf{Paper Organization.}
Section \ref{sec:background} reviews related work; Section \ref{sec:method} presents the problem formulation, research questions, and methodology; Section \ref{sec:experiment} describes the experiments and results; Section \ref{sec:discussion} discusses findings and limitations; and Section \ref{sec:conclusion} concludes with future directions.

\section{Background and Related Works} \label{sec:background}

\subsection{Psychological Techniques and Factors in the Context of Social Engineering} \label{ssec:taxonomy}
Smishing messages do not rely on technical exploits alone. They also succeed by manipulating recipients \cite{wang2021social}. We adopt the social-engineering taxonomy of Longtchi et al.~\cite{longtchi2024internet}, which defines 16 \emph{psychological techniques} (PTs), the strategies attackers use to encourage compliance (e.g., \emph{impersonation}, \emph{urgency}), and 46 \emph{psychological factors} (PFs), the human attributes these techniques exploit (e.g., \emph{trust}, \emph{fear}), grouped into five classes. The Longtchi et al. survey ~\cite{longtchi2024internet} associates smishing with 9 PTs, and Pritom et al. review ~\cite{pritom2026short} extends this to 10 PTs conceptually mapped to 40 PFs. To avoid excluding mechanisms in advance, we annotate messages using the complete taxonomy (16 PTs and 46 PFs). A detailed list is provided in our repository.

\subsection{Psychological Modeling in Social Engineering Attacks} \label{ssec:related}

\noindent\textbf{Persuasion in phishing and spam.}
Prior work has applied Cialdini's principles of persuasion \cite{cialdini2006influence} to the analysis of phishing. Ferreira et al.\cite{ferreira2015persuasion} relate these principles to broader social-engineering principles and examine their use in phishing emails. Later studies use transformer and deep-learning models to identify persuasion principles in phishing emails \cite{karki2022persuasion,tooher2025persuasion}. Yao et al. \cite{yao2025psychological} annotate phishing emails with ten cognitive biases and evaluate these biases as features for phishing detection. Pan et al.\ \cite{pan2026psychology} operationalize Cialdini's six principles and additional psycholinguistic cues in phishing emails and find that systematic one-shot prompting gives the strongest overall detection performance across four language models. In contrast, our prompted baseline is zero-shot full PT/PF taxonomy and annotation instructions. 
These studies identify persuasion cues expressed in email text but do not formulate separate prediction tasks for attacker-side techniques and recipient-oriented factors.

\noindent\textbf{Mapping manipulation techniques in scam and phishing text.}
Several recent efforts are related to our mapping task. Dalmiere et al.\ classify 40 fine-grained manipulation techniques in phishing emails using few-shot in-context learning with a large language model~\cite{dalmiere2025context}. PsyScam~\cite{ma2025psyscam} introduces a multi-label benchmark containing 9 psychological labels, grounded in established psychological theories and annotated over real-world scam reports. Their broader data collection includes an SMS-specific source, but its manually annotated classification set is constructed from reports collected from three non-SMS-specific scam trackers. Their experiments show that fine-tuned BERT and RoBERTa classifiers outperform the evaluated zero-shot large language models. PsyScam also combines some psychological constructs that SMSPsych models separately, such as \emph{authority and impersonation}, \emph{urgency and scarcity}, and \emph{pretext and trust}. A recent work by Wen et al. \cite{wen2026forensic} uses LLM-assisted annotation with human validation to identify 11 manipulation indicators in cyber-fraud victim reports for forensic profiling. SMSPsych instead separately maps attacker-side PTs and recipient-oriented PFs in raw SMS messages and compares prompted, LoRA-adapted, and encoder-based compact models.

\vspace{-1mm}
\subsection{Related Works on SMS Phishing} 

Majority of the existing AI-driven smishing related works cover smishing detection and evaluate detection performances, which is not the scope of this paper and thus left out as related works. However, Shim et al.\ \cite{shim2025llm} classify messages using five persuasion principles and use them to guide LLM-based data augmentation for downstream smishing detection, whereas \emph{SMSPsych} directly maps raw SMS messages to separate attacker-side PTs and recipient-oriented PFs. Some previous work deviates from that framing and proposed automated characterization mechanism for smishing campaigns and infrastructures through graph-based visualization \cite{sanjari2024smishviz} and understanding SMS phishing tactics and infrastructure at a deeper level \cite{nahapetyan2024sms}. %to aid analysts monitor them, and 
In another work, Agarwal et al.\cite{agarwal2025fishing} mined public user reports to characterize smishing infrastructure, targets, and strategies in addition to their usage of {\tt GPT-4o} model to annotate smishing texts with seven lures derived from Stajano and Wilson's principles \cite{stajano2011understanding}. This lure annotation is the closest work to this paper. Their work applied a single set of seven lures to smishing messages and uses {\tt GPT-4o} for dataset-wide annotation after validation against a 150-message human-annotated subset. It does not distinguish attacker-side techniques from recipient-oriented factors or compare compact mapping models. This paper, \emph{SMSPsych}, instead draws from a two-part taxonomy containing 16 attacker-side techniques (PTs) and 46 recipient-oriented factors (PFs), covers both smishing and benign messages, and evaluates multiple compact models for automated PT/PF mapping in raw SMS texts.

\vspace{-2mm}
\section{Methodology}
\label{sec:method}

\subsection{Problem Statement}
Let \(m\) be an SMS message and \(Y(m)\subseteq\mathcal{T}\cup\mathcal{F}\) its reference PT/PF label set. The task is to learn a mapping \(f:m\rightarrow\hat{Y}(m)\) that automatically identifies the psychological techniques (PTs) and psychological factors (PFs) expressed in the message. Since PT/PF annotations lack objective ground truth and unsupported explanations may mislead users, the mapping model should prioritize precision while maintaining useful recall. Furthermore, the solution should be computationally efficient enough for future real-world privacy-preserving on-device deployment scenarios.

\subsection{Research Question (RQs)} 
\label{ssec:rqs}
In this paper, we address the above mentioned problem statement through the following \textit{three RQs}:
%\begin{description}

\noindent \textbf{RQ1:} How are PTs and PFs distributed across annotated smishing and benign SMS messages?

\noindent\textbf{RQ2:} How accurately can compact language models map SMS messages to PT and PF labels, and how does fine-tuning affect performance?

\noindent\textbf{RQ3:} How frequently do the evaluated models produce predicted label sets that are fully supported by the reference annotations?

\subsection{SMSPsych: Reference Construction and PT/PF Mapping}

%Annotation
\noindent\textbf{Annotation Principle.} We label the mechanisms a message uses rather than the words it contains. A message enacts a technique and targets a factor. A label is assigned only when the message performs the corresponding manipulation or appeals to the relevant susceptibility. For example, urgency applies when the text pressures the recipient to act quickly, authority applies when it relies on an apparent position of power, and fear applies when it threatens a negative consequence. Related vocabulary alone is not sufficient. The word ``urgent'' does not by itself establish the urgency technique, and a benign message may still exhibit a factor such as liking. The annotation therefore focuses on whether the text actually performs the mechanism represented by each candidate label. Although this requires inference, it provides a consistent basis for annotation and prioritizes precision because unsupported labels can mislead downstream uses. All judgments are based only on the text provided. Because psychological categories may overlap, multiple PT or PF labels can apply to the same message when the text supports more than one mechanism. Each label is assigned only when the text performs that specific mechanism, as described above. The presence of one label does not automatically imply another. PFs are inferred from textual evidence rather than verified recipient characteristics. This is particularly important for short SMS messages, where limited context may prevent reliable identification of some psychological mechanisms.

\noindent\textbf{Annotation Procedure.} For each message, three independent frontier LLMs propose labels using taxonomy definitions and instructions to include borderline cases. %candidate label sets based on the taxonomy and annotation principle above. 
LLMs have shown competitive performance as annotators for similar labeling tasks \cite{gilardi2023chatgpt, tan2024annotation}. However, their reliability can vary across tasks \cite{kristensen2025reliable}. We therefore pool their proposed labels and use a human reviewer to determine the final annotation under the mechanism-only principle. The reviewer accepts or rejects proposed labels and may add applicable labels missed by all three models. The candidate-generation prompts, review interface, and configuration are included in our repository. %to support reproducibility.

\subsection{Selecting Candidate Models and Model Types}
We consider three PT/PF mapping approaches: 

\subsubsection{Prompted Baseline} Prompt a compact instruction-tuned language model with the taxonomy and ask it to identify the labels present in each message without task-specific training. This baseline shows how well an off-the-shelf model can perform using only the prompt. Because the model returns labels as free text, it may produce invalid output (labels outside of the taxonomy).

\subsubsection{Fine-tuned classifier} Add a multi-label classification head to a pretrained text encoder and fine-tune it on the annotated data to predict each label independently. The model produces one score for each label in its predefined output vocabulary, which consists of the taxonomy labels observed in the training data. Unlike a generative model, it can predict only labels from this set, all of which lie within the taxonomy. %

\subsubsection{Parameter-Efficient Fine-Tuning of the Generative Model} Fine-tune a generative model using low-rank adapters (LoRA) \cite{hu2022lora} while keeping original weights fixed. This approach trains only a small number of additional parameters, which reduces computational cost and lowers the risk of overfitting on limited data. The model is trained to produce the predicted labels in a structured format, which is converted into the final label set. We use a LoRA rank of $r=4$, a validation split with early stopping, weight decay, and gradient clipping to reduce overfitting and improve training stability.

\subsection{Evaluation Methods and Metrics}

We evaluate each model's predicted PT and PF labels %\footnote{of what? {\color{teal}Moe: Done}} 
against the reference annotations using \emph{precision}, \emph{recall}, and the $F_1$ score. \emph{Precision} is the fraction of the model's predictions of that label that are correct, and \emph{recall} is the fraction of the label's reference occurrences that the model recovers. A \emph{false positive} harms precision, while a \emph{false negative} harms recall. We also analyze per-label precision, recall, and $F_1$ 
using both micro and macro averages \cite{gibaja2015tutorial}. 
The micro-average combines the true positives, false positives, and false negatives across all labels, so frequent labels have more influence on the result. The macro-average calculates the score for each label separately and then gives all labels equal weight. As a result, a large gap between the micro and macro averages may indicate weaker performance on less frequent labels. Because infrequently occurring labels have limited training data and are harder to predict reliably \cite{jain2016extreme}, we report these scores only for labels that meet a minimum frequency cutoff. This cutoff is adjusted before evaluation based on dataset size, and its value as reported in Section \ref{sec:experiment}. For these scores, predictions from all models are  restricted to this evaluated label set so that comparisons use the same labels. If a model makes no predictions for a label, its precision and $F_1$ are defined as zero for consistent macro-averaging.

Since downstream uses consume a message's entire  predicted label set, we also report a message-level measure, the \textit{safe-prediction rate (SPR)}. %SPR measures how much of a model's prediction is supported by the reference labels. 
For a message $m$, the \emph{reference-support score}, $r(m)$, is the proportion of predicted labels that also appear in the reference set,
\vspace{-2mm}

\[
r(m) = 100\% \times \frac{|\hat{Y}(m) \cap Y(m)|}{|\hat{Y}(m)|}.
\]

We define $r(m)=100\%$ when $\hat{Y}(m)=\varnothing$, since an empty prediction contains no unsupported labels. The safe-prediction rate at a reference-support threshold $\tau$ is the proportion of messages whose predictions meet or exceed that level of support,

\vspace{-2mm}
\[
\mathrm{SPR}_{\tau} = \frac{1}{|M|} \sum_{m \in M} \mathbf{1}\!\left[r(m) \geq \tau\right],
\]

where $M$ is the set of messages and $\tau \in \{50\%, 60\%, 70\%, 80\%, 90\%, 100\%\}$. Here, $100\%$ threshold represents the \emph{strict} SPR. Since $r(m)=100\%$ only when $\hat{Y}(m) \subseteq Y(m)$, a strictly safe prediction contains no label absent from the reference set. This measure directly addresses our \textbf{RQ3}. Thresholds from $50\%$ to $90\%$ provide a sensitivity analysis under less strict reference-support requirements.

Next, as downstream uses rely only on taxonomy labels, SPR is computed not only over the evaluated labels but also over each model's full predicted set after restricting it to the taxonomy. This filter has no effect on the encoder, whose outputs are always taxonomy labels. The same rule is applied to all models, and $\hat{Y}(m)$ therefore denotes the normalized taxonomy-valid label set. 
Labels outside the taxonomy are reported separately through the \emph{invalid-label rate}, defined as the proportion of messages whose parsed pre-filter predictions contain at least one out-of-taxonomy label. Predictions with no taxonomy-valid labels are represented as empty sets and contribute to the \emph{empty-prediction rate} (\emph{EPR}), which is the proportion of messages for which $\hat{Y}(m)=\varnothing$. For the LoRA-adapted models, raw generations were not retained. We therefore cannot determine whether outputs with no taxonomy-valid labels were valid empty outputs, parsing failures, or outputs containing only invalid labels. For these models, \emph{EPR} measures outputs that yield no taxonomy-valid labels rather than confirmed empty predictions. The invalid-label and parsing-failure rates are unavailable.

Lastly, since empty predictions satisfy every reference-support threshold, this convention may overestimate LoRA $SPR$; $SPR$ should therefore be interpreted together with recall and EPR, because a model that predicts no labels would achieve an $SPR=1$. $SPR$ is also measured against annotations, which may not be exhaustive. We analyze data by label types (PT or PF) and by message classes (smishing or benign). We apply the same scoring rule to both classes. Benign messages may have PT/PF reference labels, and any taxonomy-valid prediction absent from a message's reference set is treated as a false positive. Out-of-taxonomy predictions are reported separately through the invalid-label rate.

\vspace{-2mm}
\section{Experimental Case Study and Results}
\label{sec:experiment}

\begin{figure*}[t]
  \centering
  \includegraphics[width=.70\textwidth, alt={Figure shows the pipeline for automated reference construction using LLMs and the process of mapping PF/PT labels in a larger dataset using compact and lightweight NLP and language models and evaluation methods.}]{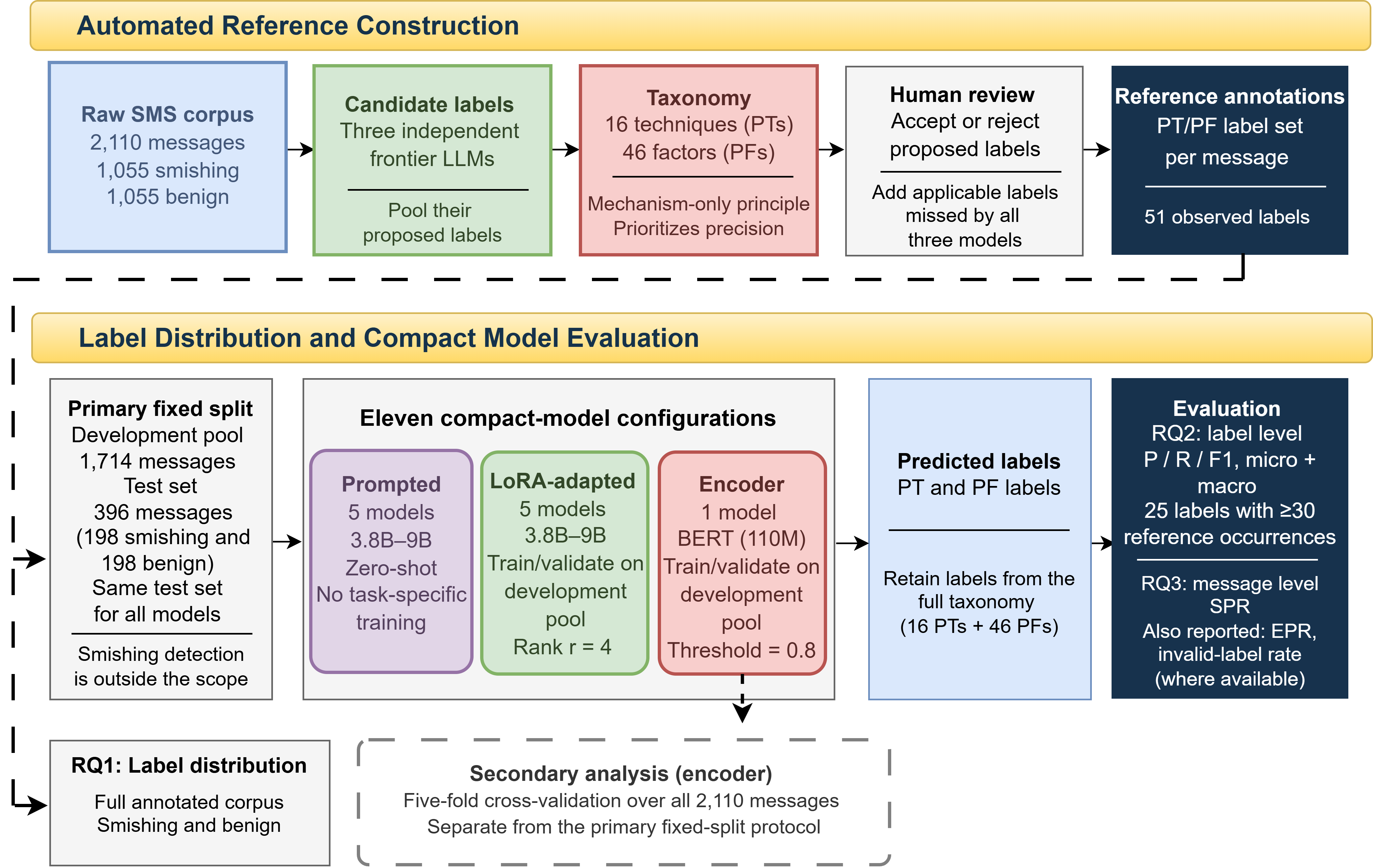}
 \caption{Experimental methodology pipeline for SMSPsych}
  \label{fig:experimental_pipeline}
\end{figure*}

\noindent\textbf{Experiment Settings:} 
We conduct the experiments on a high-performance computing system equipped with an NVIDIA A100 40\,GB GPU, using Python {\tt 3.11.15}, PyTorch {\tt 2.5.1}, Transformers {\tt 5.9.0}, PEFT {\tt 0.20.0}, and CUDA 12.1. All generative models are loaded in {\tt bfloat16} precision and use deterministic decoding, with up to 384 new tokens for prompted models and 120 tokens for LoRA-adapted models. The encoder is trained with automatic mixed precision. We evaluate how well each configuration identifies the psychological techniques (PTs) used in a message and the psychological factors (PFs) it targets. 
Smishing detection is outside of the scope of this work and each message's class is treated as a known input and is used only to report results by message class. Fig.~\ref{fig:experimental_pipeline} summarizes the experimental methodology pipeline used for this case study.

\subsection{Dataset and Reference Label Generation}
\label{ssec:data}

We build a balanced dataset of 2,110 SMS messages with 1,055 smishing from  SmishTank~\cite{timko2024smishing} and 1,055 benign messages (i.e., labeled `ham') from another SMS dataset ~\cite{mishra2023smishing}. 
After processing the data for duplicate removal, each message is annotated with the \textit{PTs} it uses and the \textit{PFs} it targets. As described in Section \ref{sec:method}, three frontier language models, namely \textit{Claude Opus 4.8} 
at temperature of 1.0, \textit{GPT-5.5}  
at a temperature of 1.0, and \textit{Grok 4.3}  
at a temperature of 0,
propose candidate labels. These LLMs are accessed through their APIs only during dataset construction, to propose reference annotations for human review; they are not among the final evaluated mapping models where we consider all compact models.  Each model receives the annotation instructions through a system prompt, has a maximum output length of $1024$ tokens, and accessed  through its provider's API using authenticated credentials. A human reviewer then examines the candidates and selects the final labels. The reviewer rejected 55.4\% of LLM-proposed labels (52.4\% PTs; 58.7\% PFs), changing the candidate set for 84.4\% of messages. No labels were added. Of the $16$ \textit{PTs} and $46$ \textit{PFs} in the full taxonomy, $51$ appear in the dataset. Table~\ref{tab:label_dist} shows the occurrences of each observed label in smishing and benign messages. We hold out a fixed test set of $396$ messages (18.8\% of the data), split equally into $198$ smishing and $198$ benign messages. Under the primary fixed-split protocol, these messages are not used for training or validation. The remaining $1{,}714$ messages ($857$ smishing and $857$ benign) form the development pool, from which each fine-tuned configuration reserves a validation subset (Section~\ref{ssec:setup}). 
The development pool and test set do not overlap.

\vspace{-2mm}
\subsection{Compact Models for Automated Annotation}
We evaluate eleven model configurations across three model families described in Section \ref{sec:method}, all based on the same taxonomy of 16 techniques and 46 factors. The \emph{prompted baselines} include five compact instruction-tuned language models evaluated with zero-shot. The \emph{LoRA fine-tuned generative models} adapt the same five base models using low-rank adapters. Since each model is also evaluated as a prompted baseline, we can examine the effect of fine-tuning without changing the underlying model. The \emph{fine-tuned encoder} uses \texttt{bert-base-uncased} \cite{devlin2019bert} with 110M parameters and a multi-label classification head. Its outputs cover all labels observed in the training data.  
Table \ref{tab:model-configs} lists all model configurations.

\begin{table}[!b]
\centering
\footnotesize
\setlength{\tabcolsep}{3pt}
\renewcommand{\arraystretch}{1.1}
\caption{Three PT/PF mapping Approaches and their eleven model configurations.}
\label{tab:model-configs}
\resizebox{0.75\linewidth}{!}{
\begin{tabular}{@{}p{0.26\columnwidth}p{0.39\columnwidth}p{0.24\columnwidth}@{}}
\toprule
Approach & Model configurations & Output \\
\midrule
Prompted baseline
& Gemma-4-E4B (4B) %\cite{gemmateam2026gemma4}
\newline
  Qwen3.5-9B %\cite{qwen35} 
  \newline
  Qwen3.5-4B %\cite{qwen35} 
  \newline
  Llama-3.1-8B %\cite{grattafiori2024llama3} 
  \newline
  Phi-3-mini (3.8B) %\cite{abdin2024phi3} 
& Free-text label set \\

\addlinespace
LoRA-adapted
& Gemma-4-E4B (4B) \newline
  Qwen3.5-9B \newline
  Qwen3.5-4B \newline
  Llama-3.1-8B \newline
  Phi-3-mini (3.8B)
& Structured label set \\

\addlinespace
Fine-tuned classifier
& \texttt{bert-base-uncased} (110M)
& Per-label probabilities \\
\bottomrule
\end{tabular}
}
\end{table}

\vspace{-2mm}
\subsection{Training and PF/PT Label Mapping}
\label{ssec:setup}

The prompted baselines are evaluated zero-shot on the fixed 396-message test set. The LoRA-adapted models and encoder use the 1{,}714-message development pool for training and validation and are evaluated on the same test set. However, their validation splits differ: 15\% for BERT and 10\% for LoRA (1,457 vs. 1,543 training examples). Separately, we conduct a five-fold cross-validation analysis for the encoder over all $2,110$ messages.

\noindent\textbf{Prompted Models:} Each prompted baseline receives the full taxonomy and annotation principle in a zero-shot prompt and returns a label set for each message using deterministic decoding. Because the labels are generated as free text, the models may produce invalidly formatted outputs or labels outside the taxonomy.

\noindent\textbf{Fine-Tuned Classifier:} For the primary fixed-split experiment, the 1{,}714 non-test messages form the encoder development pool. We shuffle this pool using seed 42 and reserve 257 messages, or 15\%, for validation. The remaining 1457 messages are used for parameter updates with binary cross-entropy loss. The encoder produces an independent probability for each label in its output vocabulary, which contains the taxonomy labels observed in the training data. A label is predicted when its probability is at least $0.8$. This threshold is fixed before evaluation on the 396-message test set. The checkpoint with the highest validation micro-F1 at this threshold is retained, with early stopping after four epochs without improvement. The validation subset is used only for early stopping and checkpoint selection, not for threshold selection. The higher threshold favors precision over recall by requiring stronger confidence before assigning a label, which aligns with the task objective. We evaluate the encoder under two protocols. The primary protocol uses the 1714-message development pool and the separate 396 message test set for the head-to-head comparison.  The second, a secondary analysis, uses five-fold cross-validation over all 2110 messages. In each fold, 15\% of the training folds is held out for validation, which is used only for early stopping and checkpoint selection, and the threshold remains fixed at 0.8.%

\noindent\textbf{LoRA-Adapted Models:} 
Each base model is adapted using LoRA~\cite{hu2022lora} with rank $r=4$, $\alpha=16$, and dropout $0.05$, while keeping base weights frozen. Of the 1,714 non-test messages, 10\% (171) are reserved for validation using a fixed seed of 42, and the remaining 1,543 are used for training; the same split is used across all five models and is disjoint from the 396-message test set. Training uses a maximum sequence length of 512 tokens, weight decay, gradient clipping, and early stopping after two epochs without validation-loss improvement. The checkpoint with the lowest validation loss is retained. At inference, models return JSON containing predicted techniques and factors. We extract and parse the JSON, lowercase labels, remove duplicates, and retain only taxonomy-valid labels. Unparseable outputs or outputs containing no valid labels are treated as empty predictions.

\begin{table}[!h]
\centering
\scriptsize
\setlength{\tabcolsep}{5pt}

\caption{Label distribution across the full annotated dataset. Each cell gives the message counts (frequency) for corresponding labels.} 
\label{tab:label_dist}
\resizebox{0.70\linewidth}{!}{
\begin{tabular}{lrrr}
\toprule
Label & Smishing & Benign & Total \\
\midrule
\multicolumn{4}{l}{\textit{Techniques (PT)}} \\
pretexting              & 801 & 53  & 854 \\
impersonation           & 656 & 3   & 659 \\
urgency                 & 515 & 31  & 546 \\
trusted relationship    & 485 & 42  & 527 \\
incentive and motivator & 410 & 15  & 425 \\
attention grabbing      & 239 & 35  & 274 \\
affection trust         & 46  & 165 & 211 \\
personalization         & 129 & 67  & 196 \\
persuasion              & 106 & 51  & 157 \\
visual deception        & 128 & 0   & 128 \\
contextualization       & 39  & 89  & 128 \\
loss aversion           & 91  & 1   & 92  \\
decoy effect            & 76  & 0   & 76  \\
quid pro quo            & 27  & 6   & 33  \\
foot-in-the-door        & 3   & 2   & 5   \\
\midrule
\multicolumn{4}{l}{\textit{Factors (PF)}} \\
trust             & 804 & 136 & 940 \\
fear              & 463 & 15  & 478 \\
authority         & 389 & 12  & 401 \\
greed             & 372 & 13  & 385 \\
curiosity         & 294 & 46  & 340 \\
liking            & 34  & 172 & 206 \\
impulsivity       & 87  & 0   & 87  \\
loneliness        & 34  & 44  & 78  \\
sympathy          & 6   & 58  & 64  \\
scarcity          & 47  & 3   & 50  \\
vulnerability     & 34  & 2   & 36  \\
impatience        & 20  & 9   & 29  \\
hurry             & 24  & 3   & 27  \\
reciprocation     & 17  & 8   & 25  \\
social proof      & 18  & 4   & 22  \\
empathy           & 1   & 20  & 21  \\
openness          & 4   & 7   & 11  \\
agreeableness     & 2   & 9   & 11  \\
consistency       & 2   & 8   & 10  \\
respect           & 2   & 8   & 10  \\
busyness          & 1   & 7   & 8   \\
laziness          & 6   & 2   & 8   \\
extraversion      & 1   & 6   & 7   \\
stress            & 1   & 5   & 6   \\
submissiveness    & 3   & 3   & 6   \\
conscientiousness & 0   & 4   & 4   \\
hopelessness      & 0   & 4   & 4   \\
neuroticism       & 0   & 3   & 3   \\
cognitive miser   & 2   & 0   & 2   \\
workload          & 0   & 2   & 2   \\
vigilance         & 0   & 1   & 1   \\
self-efficacy     & 0   & 1   & 1   \\
freewheeling      & 0   & 1   & 1   \\
expertise         & 0   & 1   & 1   \\
subjective norm   & 0   & 1   & 1   \\
disobedience      & 0   & 1   & 1   \\
\bottomrule
\end{tabular}
}
\end{table}

\vspace{-1mm}
\subsection{Evaluation Results}
\label{ssec:eval}

We report precision, recall, and $F_1$ for each label, as well as micro and macro averages. We also report the safe-prediction rate (SPR) for each message defined in Section \ref{sec:method}. Although the models predict over their full output spaces, per-label and averaged results are reported only for labels with at least 30 reference occurrences in the full annotated corpus. This minimum label-frequency cutoff includes 25 labels, with 14 techniques and 11 factors. Consequently, our results do not establish that every label in the taxonomy can be reliably inferred from SMS text. The cutoff is fixed in advance based on dataset size rather than tuned against the results to improve the stability of per-label estimates.
Predicted labels outside the evaluated set do not contribute to the per-label, micro, or macro scores. However, unsupported labels still affect SPR because SPR is computed over the full predicted label set. We report precision, recall, and $F_1$ over all messages and separately for smishing messages. SPR is reported separately for smishing and benign messages at reference-support thresholds of ${50, 60, 70, 80, 90, 100}\%$. A prediction satisfies a threshold when at least that proportion of its predicted labels appears in the reference set. We use the $100\%$ threshold as the strict SPR measure for RQ3 and report thresholds from $50\%$ to $90\%$ as a sensitivity analysis. We also report the empty-prediction rate (EPR) so that SPR can be interpreted alongside how often a model produces no taxonomy-valid labels.

\vspace{-1mm}
\subsection{Insights and Highlights from Results} 
\subsubsection{Distribution of Psychological Techniques and Factors}
\label{ssec:distribution}

Table~\ref{tab:label_dist} reports the distribution of all 51 observed PT and PF labels across smishing and benign messages. Because a message may receive more than one label, the counts do not sum to the number of messages in each class. Among the smishing messages, the most frequent techniques are %\emph{pretexting} 
\emph{pretexting} (801), \emph{impersonation} (656), \emph{urgency} (515), and \emph{trusted relationship} (485). The most frequent factors are \emph{trust} (804), \emph{fear} (463), \emph{authority} (389), and \emph{greed} (372). These marginal frequencies show that deceptive sender actions and appeals to trust, fear, authority, and personal gain are prominent in the annotated smishing messages. They do not establish which techniques and factors occur together within %individual 
messages.

Several labels are more frequent among benign messages including the techniques \emph{affection trust} (165) and \emph{contextualization} (89) and the factors \emph{liking} (172) and \emph{sympathy} (58). Legitimate messages may also use persuasive mechanisms without constituting smishing. PT and PF labels are therefore not exclusive indicators of malicious intent and should not be used as independent smishing classification rules. Instead, the distributions \textbf{answer RQ1} by showing how the annotated mechanisms differ across the two message classes.

\subsubsection{Overall Mapping Performance} \label{ssec:overall}
Table~\ref{tab:full_micro_macro}  reports results over all messages (upper panel) and smishing messages (lower panel). On smishing messages, LoRA adaptation raises PT and PF micro-F1 for all five generative models, from 0.32–0.65 in the zero-shot setting to a narrower range of 0.73–0.82. The gains are not uniform for micro-precision and SPR: for Gemma-4-E4B, LoRA lowers smishing PT micro-precision from 0.70 to 0.68, PF micro-precision from 0.82 to 0.76, and strict SPR from 0.33 to 0.12. The best LoRA results are a PT micro-F1 of 0.78 (Qwen3.5-9B) and a PF micro-F1 of 0.82 (Qwen3.5-4B). The 110M-parameter encoder reaches 0.74 and 0.77, only 0.04 and 0.05 lower. With approximately $35$ to $80\times$ fewer parameters than the generative models, the encoder is a promising candidate for resource-constrained deployment, although parameter count alone does not establish on-device efficiency. Under a separate five-fold cross-validation protocol over all 2,110 messages, it achieves a pooled micro-precision of $0.90$ and a strict SPR of $0.83$. Complete per-label and aggregate cross-validation results are reported in Table~\ref{tab:bert_kfold}.
\subsubsection{Per-Label Performance}
\label{ssec:perlabel}
Macro-$F_1$ is lower than micro-$F_1$ for every configuration, which is consistent with weaker performance on less frequent labels. The gap is largest for the encoder. On smishing factors, its micro-$F_1$ is $0.77$, while its macro-$F_1$ is $0.40$. Table~\ref{tab:per_label_f1} shows that the encoder obtains zero $F_1$ on six evaluated labels (decoy effect, quid pro quo, impulsivity, liking, sympathy, and vulnerability), and low $F_1$ on scarcity (0.22) and loss aversion (0.20). All eight labels have at most 14 reference occurrences in the smishing test subset. Vulnerability remains particularly difficult across all configurations ($F_1 \leq 0.03$), although its test support is only one. All models also perform poorly on impulsivity (best $F_1 = 0.36$). Several LoRA-adapted models score higher on most of these labels. The encoder therefore provides higher micro-precision and more conservative predictions, with micro-F1 close to the strongest LoRA-adapted models, while the LoRA-adapted models  %provide 
achieve higher macro-F1 and better coverage of some less frequent labels at the cost of larger model size and lower micro-precision.

\begin{table*}[!t]\centering\footnotesize\setlength{\tabcolsep}{4pt}
\setlength{\tabcolsep}{6.8pt}
\renewcommand{\arraystretch}{1.1} 

\caption{Per-label $F_1$ on smishing messages for all models. Labels are the 25 evaluated classes; \textbf{Sup} denotes label occurrences in the test set. $L$=LoRA, $P$=prompted. Best per label in \textbf{bold}.}
\label{tab:per_label_f1}
\resizebox{0.75\linewidth}{!}{
\begin{tabular}{lrccccccccccc}
\toprule
Label & Sup & BERT & Gem$_L$ & Qw4$_L$ & Qw9$_L$ & Lla$_L$ & Phi$_L$ & Gem$_P$ & Qw9$_P$ & Qw4$_P$ & Lla$_P$ & Phi$_P$ \\
\midrule
\multicolumn{13}{l}{\textit{Techniques (PT)}} \\
pretexting & 133 & \textbf{0.88} & 0.83 & 0.85 & 0.87 & 0.86 & 0.85 & 0.67 & 0.84 & 0.80 & 0.82 & 0.49 \\
impersonation & 117 & \textbf{0.91} & 0.88 & 0.90 & 0.89 & 0.88 & 0.84 & 0.29 & 0.79 & 0.76 & 0.00 & 0.02 \\
urgency & 79 & 0.71 & 0.77 & \textbf{0.80} & 0.77 & 0.79 & 0.77 & 0.72 & 0.68 & 0.64 & 0.64 & 0.58 \\
incentive and motivator & 74 & 0.80 & 0.93 & \textbf{0.94} & 0.90 & 0.92 & 0.90 & 0.79 & 0.87 & 0.78 & 0.72 & 0.76 \\
trusted relationship & 57 & \textbf{0.68} & 0.61 & 0.62 & 0.65 & 0.59 & 0.60 & 0.47 & 0.26 & 0.00 & 0.03 & 0.53 \\
attention grabbing & 38 & 0.44 & 0.59 & 0.60 & 0.60 & \textbf{0.64} & 0.62 & 0.50 & 0.39 & 0.33 & 0.33 & 0.36 \\
visual deception & 19 & 0.38 & \textbf{0.67} & 0.33 & 0.40 & 0.18 & 0.28 & 0.07 & 0.28 & 0.30 & 0.18 & 0.10 \\
persuasion & 15 & 0.29 & 0.44 & 0.35 & 0.39 & \textbf{0.46} & 0.40 & 0.17 & 0.25 & 0.00 & 0.23 & 0.15 \\
personalization & 14 & 0.27 & 0.42 & 0.57 & \textbf{0.67} & 0.39 & 0.35 & 0.00 & 0.22 & 0.24 & 0.14 & 0.17 \\
decoy effect & 14 & 0.00 & 0.42 & \textbf{0.49} & 0.13 & 0.46 & 0.36 & 0.00 & 0.00 & 0.00 & 0.21 & 0.27 \\
affection trust & 8 & 0.50 & 0.75 & 0.84 & \textbf{0.89} & 0.71 & 0.60 & 0.80 & 0.62 & 0.33 & 0.67 & 0.26 \\
contextualization & 5 & 0.33 & 0.25 & 0.36 & 0.33 & \textbf{0.60} & 0.42 & 0.00 & 0.00 & 0.00 & 0.00 & 0.04 \\
loss aversion & 5 & 0.20 & \textbf{0.57} & 0.25 & 0.53 & 0.32 & 0.40 & 0.18 & 0.46 & 0.29 & 0.00 & 0.06 \\
quid pro quo & 3 & 0.00 & \textbf{0.57} & 0.40 & 0.33 & 0.40 & 0.00 & 0.00 & 0.00 & 0.04 & 0.09 & 0.04 \\
\midrule
\multicolumn{13}{l}{\textit{Factors (PF)}} \\
trust & 146 & 0.90 & 0.89 & \textbf{0.91} & 0.88 & 0.89 & 0.86 & 0.60 & 0.78 & 0.86 & 0.75 & 0.73 \\
fear & 80 & 0.86 & 0.85 & \textbf{0.90} & 0.86 & 0.86 & 0.86 & 0.76 & 0.68 & 0.70 & 0.60 & 0.30 \\
greed & 64 & 0.84 & \textbf{0.89} & 0.88 & 0.88 & 0.88 & 0.83 & 0.68 & 0.81 & 0.63 & 0.34 & 0.46 \\
authority & 61 & 0.53 & 0.72 & 0.68 & \textbf{0.73} & 0.67 & 0.66 & 0.00 & 0.23 & 0.32 & 0.21 & 0.31 \\
curiosity & 42 & 0.63 & 0.59 & \textbf{0.73} & 0.71 & 0.69 & 0.69 & 0.54 & 0.64 & 0.54 & 0.40 & 0.38 \\
scarcity & 8 & 0.22 & \textbf{0.88} & 0.77 & 0.80 & 0.77 & 0.50 & 0.00 & 0.26 & 0.29 & 0.17 & 0.18 \\
impulsivity & 8 & 0.00 & 0.31 & 0.22 & 0.36 & 0.22 & \textbf{0.36} & 0.00 & 0.07 & 0.00 & 0.06 & 0.12 \\
loneliness & 8 & 0.40 & 0.86 & 0.80 & \textbf{0.88} & 0.67 & 0.62 & \textbf{0.88} & 0.40 & 0.31 & 0.13 & 0.13 \\
liking & 6 & 0.00 & \textbf{0.60} & 0.55 & 0.25 & 0.46 & 0.55 & 0.29 & 0.21 & 0.29 & 0.10 & 0.05 \\
sympathy & 2 & 0.00 & 0.40 & 0.67 & \textbf{1.00} & \textbf{1.00} & 0.80 & 0.67 & 0.67 & 0.00 & 0.07 & 0.04 \\
vulnerability & 1 & 0.00 & 0.00 & 0.00 & 0.00 & 0.00 & 0.00 & 0.00 & 0.00 & 0.00 & \textbf{0.03} & 0.02 \\
\bottomrule
\end{tabular}
}
\end{table*}

\subsubsection{Safe-Prediction Rate (SPR)}
\label{ssec:safety}
Table~\ref{tab:spr_by_class} reports SPR by message class. The encoder achieves the highest SPR for both classes at every threshold. At the strict $100\%$ threshold, its SPR is $0.38$ on smishing messages and $0.91$ on benign messages. Its smishing EPR is only $0.01$, so its smishing SPR is not primarily driven by empty predictions. Its benign EPR is $0.81$, so its benign SPR mostly reflects empty predictions. Of the 198 benign test messages, 116 have empty reference label sets. BERT produces empty predictions for 112 of these messages but also for 49 of the 82 benign messages with nonempty reference sets. It assigns unsupported labels to only 4 of the 116 reference-empty messages (3\%), compared with 34\%--86\% for the prompted models. Prompted Gemma-4-E4B has a higher strict smishing SPR of $0.33$ than every LoRA-adapted model, whose values range from $0.12$ to $0.20$. This result is consistent with its low recall and relatively high micro-precision. The other four prompted models have the lowest strict smishing SPR values, ranging from $0.01$ to $0.05$. The five prompted models also occupy the five lowest strict benign SPR values, ranging from $0.12$ to $0.57$. On smishing messages, SPR drops sharply as the threshold becomes stricter. For example, the LoRA-adapted models decline from $0.85$--$0.90$ at the $50\%$ threshold to $0.12$--$0.20$ at the $100\%$ threshold. Prompted models emit out-of-taxonomy labels, such as \emph{love} and \emph{opioid use}, in $1\%$--$5\%$ of messages. This rate is zero for the encoder by design and unavailable for the LoRA-adapted models, whose raw outputs were not retained. Most LoRA outputs with no parsed labels occur on benign messages with empty reference sets, which is consistent with valid empty predictions, but parsing failures cannot be ruled out.

\vspace{-1.5mm}
\section{Discussion and Limitations}
\label{sec:discussion}
\textbf{RQ1 context.} The label distributions (Table~\ref{tab:label_dist}) show that smishing and benign messages differ in the mechanisms they use. Smishing messages favor deceptive techniques and appeals to trust, fear, authority, and greed, while benign messages more often use techniques such as \emph{affection trust} and \emph{contextualization} and factors such as \emph{liking} and \emph{sympathy}. Because several labels appear in both classes, no single mechanism is an exclusive or sufficient indicator of smishing. The counts are also marginal frequencies, so we make no claims about which mechanisms occur together.

\begin{table*}[!t]
\centering
\scriptsize
\setlength{\tabcolsep}{5.7pt}
\renewcommand{\arraystretch}{1.1}

\caption{PT/PF mapping results on the 396-message test set for all messages and the smishing subset. Precision (P), recall (R), and $F_1$ are reported under micro- and macro-averaging across 25 labels. SPR denotes the safe-prediction rate; $100\%$ is the strict threshold, at which no predicted label is absent from the reference set. Best values per panel are shown in \textbf{bold}.}
\label{tab:full_micro_macro}
\resizebox{0.85\linewidth}{!}{
\begin{tabular}{ll cccccc cccccc cccccc}
\toprule
 & & \multicolumn{6}{c}{PT} & \multicolumn{6}{c}{PF} & \multicolumn{6}{c}{SPR at correctness threshold (\%)} \\
\cmidrule(lr){3-8}\cmidrule(lr){9-14}\cmidrule(lr){15-20}
 & & \multicolumn{3}{c}{micro} & \multicolumn{3}{c}{macro} & \multicolumn{3}{c}{micro} & \multicolumn{3}{c}{macro} & & & & & & \\
\cmidrule(lr){3-5}\cmidrule(lr){6-8}\cmidrule(lr){9-11}\cmidrule(lr){12-14}
Model & Size & P & R & $F_1$ & P & R & $F_1$ & P & R & $F_1$ & P & R & $F_1$ & 50 & 60 & 70 & 80 & 90 & 100 \\
\midrule
\multicolumn{20}{l}{\textbf{All messages (smishing and benign pooled)}} \\
\midrule
\multicolumn{20}{l}{\textit{Prompted (zero-shot)}} \\
Gemma-4-E4B  & 4B   & 0.59 & 0.45 & 0.51 & 0.46 & 0.32 & 0.34 & 0.68 & 0.44 & 0.53 & 0.47 & 0.35 & 0.35 & 0.70 & 0.51 & 0.41 & 0.39 & 0.35 & 0.35 \\
Qwen3.5-9B   & 9B   & 0.52 & 0.70 & 0.59 & 0.41 & 0.52 & 0.41 & 0.58 & 0.58 & 0.58 & 0.47 & 0.48 & 0.43 & 0.64 & 0.48 & 0.35 & 0.33 & 0.30 & 0.30 \\
Qwen3.5-4B   & 4B   & 0.46 & 0.61 & 0.53 & 0.33 & 0.42 & 0.33 & 0.56 & 0.65 & 0.60 & 0.40 & 0.44 & 0.40 & 0.52 & 0.35 & 0.26 & 0.25 & 0.23 & 0.23 \\
Llama-3.1-8B & 8B   & 0.37 & 0.49 & 0.42 & 0.30 & 0.39 & 0.26 & 0.26 & 0.50 & 0.34 & 0.26 & 0.49 & 0.26 & 0.30 & 0.16 & 0.12 & 0.10 & 0.10 & 0.10 \\
Phi-3-mini   & 3.8B & 0.16 & 0.52 & 0.24 & 0.18 & 0.57 & 0.22 & 0.13 & 0.55 & 0.21 & 0.12 & 0.58 & 0.17 & 0.07 & 0.06 & 0.06 & 0.06 & 0.06 & 0.06 \\
\cmidrule(lr){1-20}
\multicolumn{20}{l}{\textit{LoRA fine-tuned}} \\
Gemma-4-E4B  & 4B   & 0.64 & \textbf{0.82} & 0.72 & 0.55 & \textbf{0.67} & \textbf{0.59} & 0.67 & 0.81 & 0.73 & 0.56 & 0.66 & 0.60 & 0.82 & 0.70 & 0.57 & 0.49 & 0.37 & 0.36 \\
Qwen3.5-4B   & 4B   & 0.67 & 0.79 & 0.73 & 0.53 & 0.61 & 0.56 & 0.75 & 0.79 & \textbf{0.77} & \textbf{0.65} & 0.63 & 0.62 & 0.90 & 0.82 & 0.68 & 0.61 & 0.48 & 0.48 \\
Qwen3.5-9B   & 9B   & 0.70 & 0.78 & \textbf{0.74} & \textbf{0.62} & 0.59 & 0.55 & 0.72 & 0.83 & \textbf{0.77} & 0.62 & \textbf{0.70} & \textbf{0.65} & 0.89 & 0.80 & 0.70 & 0.61 & 0.49 & 0.49 \\
Llama-3.1-8B & 8B   & 0.62 & 0.80 & 0.70 & 0.54 & 0.66 & 0.55 & 0.67 & \textbf{0.84} & 0.75 & 0.60 & 0.66 & 0.61 & 0.82 & 0.69 & 0.58 & 0.47 & 0.38 & 0.37 \\
Phi-3-mini   & 3.8B & 0.62 & 0.78 & 0.69 & 0.46 & 0.58 & 0.50 & 0.67 & 0.79 & 0.72 & 0.53 & 0.59 & 0.55 & 0.84 & 0.72 & 0.62 & 0.53 & 0.43 & 0.43 \\
\cmidrule(lr){1-20}
\multicolumn{20}{l}{\textit{Fine-tuned encoder}} \\
BERT (all-label) & 110M & \textbf{0.75} & 0.66 & 0.70 & 0.53 & 0.40 & 0.43 & \textbf{0.82} & 0.64 & 0.72 & 0.60 & 0.36 & 0.41 & \textbf{0.93} & \textbf{0.88} & \textbf{0.81} & \textbf{0.76} & \textbf{0.65} & \textbf{0.65} \\
\midrule
\multicolumn{20}{l}{\textbf{Smishing messages}} \\
\midrule
\multicolumn{20}{l}{\textit{Prompted (zero-shot)}} \\
Gemma-4-E4B  & 4B   & 0.70 & 0.44 & 0.54 & 0.43 & 0.31 & 0.33 & 0.82 & 0.43 & 0.56 & 0.50 & 0.36 & 0.40 & 0.83 & 0.64 & 0.45 & 0.40 & 0.33 & 0.33 \\
Qwen3.5-9B   & 9B   & 0.53 & 0.73 & 0.62 & 0.41 & 0.51 & 0.40 & 0.64 & 0.59 & 0.61 & 0.56 & 0.43 & 0.43 & 0.58 & 0.35 & 0.15 & 0.10 & 0.05 & 0.05 \\
Qwen3.5-4B   & 4B   & 0.50 & 0.65 & 0.56 & 0.33 & 0.41 & 0.32 & 0.63 & 0.66 & 0.65 & 0.38 & 0.38 & 0.36 & 0.48 & 0.20 & 0.07 & 0.04 & 0.01 & 0.01 \\
Llama-3.1-8B & 8B   & 0.43 & 0.51 & 0.47 & 0.33 & 0.39 & 0.29 & 0.32 & 0.48 & 0.38 & 0.31 & 0.53 & 0.26 & 0.31 & 0.12 & 0.08 & 0.04 & 0.03 & 0.03 \\
Phi-3-mini   & 3.8B & 0.25 & 0.51 & 0.34 & 0.31 & 0.57 & 0.27 & 0.23 & 0.52 & 0.32 & 0.26 & 0.61 & 0.25 & 0.02 & 0.01 & 0.01 & 0.01 & 0.01 & 0.01 \\
\cmidrule(lr){1-20}
\multicolumn{20}{l}{\textit{LoRA fine-tuned}} \\
Gemma-4-E4B  & 4B   & 0.68 & \textbf{0.86} & 0.76 & 0.59 & 0.69 & \textbf{0.62} & 0.76 & 0.86 & 0.81 & 0.63 & 0.66 & 0.63 & 0.89 & 0.73 & 0.53 & 0.38 & 0.14 & 0.12 \\
Qwen3.5-4B   & 4B   & 0.69 & 0.85 & 0.76 & 0.56 & 0.67 & 0.59 & 0.78 & 0.83 & \textbf{0.82} & \textbf{0.69} & 0.64 & 0.65 & 0.90 & 0.80 & 0.57 & 0.43 & 0.18 & 0.17 \\
Qwen3.5-9B   & 9B   & 0.72 & 0.84 & \textbf{0.78} & \textbf{0.70} & 0.64 & 0.60 & 0.75 & \textbf{0.88} & 0.81 & 0.66 & \textbf{0.72} & \textbf{0.67} & 0.90 & 0.77 & 0.62 & 0.45 & 0.21 & 0.20 \\
Llama-3.1-8B & 8B   & 0.66 & 0.85 & 0.74 & 0.57 & \textbf{0.70} & 0.58 & 0.73 & \textbf{0.88} & 0.80 & 0.66 & 0.68 & 0.65 & 0.87 & 0.69 & 0.52 & 0.32 & 0.13 & 0.12 \\
Phi-3-mini   & 3.8B & 0.65 & 0.83 & 0.73 & 0.48 & 0.64 & 0.53 & 0.72 & 0.85 & 0.78 & 0.58 & 0.67 & 0.61 & 0.85 & 0.66 & 0.49 & 0.32 & 0.13 & 0.12 \\
\cmidrule(lr){1-20}
\multicolumn{20}{l}{\textit{Fine-tuned encoder}} \\
BERT (all-label) & 110M & \textbf{0.76} & 0.73 & 0.74 & 0.57 & 0.43 & 0.46 & \textbf{0.83} & 0.72 & 0.77 & 0.54 & 0.36 & 0.40 & \textbf{0.91} & \textbf{0.85} & \textbf{0.70} & \textbf{0.60} & \textbf{0.38} & \textbf{0.38} \\
\bottomrule
\end{tabular}
}
\end{table*}

\textbf{RQ2 context.} LoRA adaptation improves micro-$F_1$ for all five generative models and narrows the gap between them (see Table~\ref{tab:full_micro_macro}), which suggests that task-specific training helps the models learn the label definitions and annotation rules. The gain does not extend to every metric: for \emph{Gemma-4-E4B}, micro-precision and strict SPR decrease on smishing messages. Since the experiment does not control model scale, architecture, or pretraining data, it shows a benefit of fine-tuning within the evaluated configurations. The competitive performance of the non-generative BERT encoder suggests that results do not depend solely on similarity to the annotating LLMs, although bias in the reference annotations cannot be ruled out. %but not that fine-tuning matters more than model scale. 
Together with the per-label results, the micro--macro gap, which is largest for the encoder, shows that micro-averages can conceal weak performance on less frequent labels. Both averages are therefore needed.

\begin{table*}[!t]
\centering
\footnotesize
\setlength{\tabcolsep}{6.8pt}
\renewcommand{\arraystretch}{1.1} 

\caption{SPR by message class on the 396-message test set. A prediction meets a threshold when at least that proportion of predicted labels matches the reference set; 100\% is the strict SPR. EPR and Inv. denote the empty-prediction and invalid-label rates, respectively. Best SPR values are shown in \textbf{bold}.}

\label{tab:spr_by_class}
\resizebox{0.80\linewidth}{!}{
\begin{tabular}{ll cccccc cccccc cc c}
\toprule
 & & \multicolumn{6}{c}{Smishing SPR at threshold (\%)} & \multicolumn{6}{c}{Benign SPR at threshold (\%)} & \multicolumn{2}{c}{EPR} & \\
\cmidrule(lr){3-8}\cmidrule(lr){9-14}\cmidrule(lr){15-16}
Model & Size & 50 & 60 & 70 & 80 & 90 & 100 & 50 & 60 & 70 & 80 & 90 & 100 & smish & benign & Inv. \\
\midrule
\multicolumn{17}{l}{\textit{Prompted (zero-shot)}} \\
Gemma-4-E4B  & 4B   & 0.83 & 0.64 & 0.45 & 0.40 & 0.33 & 0.33 & 0.56 & 0.39 & 0.38 & 0.38 & 0.38 & 0.38 & 0.00 & 0.25 & 0.01 \\
Qwen3.5-9B   & 9B   & 0.58 & 0.35 & 0.15 & 0.10 & 0.05 & 0.05 & 0.71 & 0.62 & 0.57 & 0.57 & 0.57 & 0.57 & 0.01 & 0.47 & 0.01 \\
Qwen3.5-4B   & 4B   & 0.48 & 0.20 & 0.07 & 0.04 & 0.01 & 0.01 & 0.55 & 0.49 & 0.46 & 0.46 & 0.46 & 0.46 & 0.01 & 0.40 & 0.01 \\
Llama-3.1-8B & 8B   & 0.31 & 0.12 & 0.08 & 0.04 & 0.03 & 0.03 & 0.28 & 0.21 & 0.17 & 0.17 & 0.17 & 0.17 & 0.02 & 0.14 & 0.02 \\
Phi-3-mini   & 3.8B & 0.02 & 0.01 & 0.01 & 0.01 & 0.01 & 0.01 & 0.13 & 0.12 & 0.12 & 0.12 & 0.12 & 0.12 & 0.01 & 0.12 & 0.05 \\
\midrule
\multicolumn{17}{l}{\textit{LoRA fine-tuned}} \\
Gemma-4-E4B  & 4B   & 0.89 & 0.73 & 0.53 & 0.38 & 0.14 & 0.12 & 0.75 & 0.67 & 0.61 & 0.61 & 0.60 & 0.60 & 0.01 & 0.54 & --- \\
Qwen3.5-4B   & 4B   & 0.90 & 0.80 & 0.57 & 0.43 & 0.18 & 0.17 & 0.89 & 0.84 & 0.80 & 0.79 & 0.79 & 0.79 & 0.01 & 0.73 & --- \\
Qwen3.5-9B   & 9B   & 0.90 & 0.77 & 0.62 & 0.45 & 0.21 & 0.20 & 0.89 & 0.83 & 0.78 & 0.78 & 0.77 & 0.77 & 0.01 & 0.68 & --- \\
Llama-3.1-8B & 8B   & 0.87 & 0.69 & 0.52 & 0.32 & 0.13 & 0.12 & 0.76 & 0.68 & 0.65 & 0.63 & 0.63 & 0.63 & 0.01 & 0.54 & --- \\
Phi-3-mini   & 3.8B & 0.85 & 0.66 & 0.49 & 0.32 & 0.13 & 0.12 & 0.83 & 0.79 & 0.74 & 0.73 & 0.73 & 0.73 & 0.00 & 0.67 & --- \\
\midrule
\multicolumn{17}{l}{\textit{Fine-tuned encoder}} \\
BERT (all-label) & 110M & \textbf{0.91} & \textbf{0.85} & \textbf{0.70} & \textbf{0.60} & \textbf{0.38} & \textbf{0.38} & \textbf{0.94} & \textbf{0.91} & \textbf{0.91} & \textbf{0.91} & \textbf{0.91} & \textbf{0.91} & 0.01 & 0.81 & 0.00 \\
\bottomrule
\end{tabular}
}
\end{table*}

\textbf{RQ3 context.} Strict SPR (Table~\ref{tab:spr_by_class}) evaluates the complete taxonomy-restricted predicted label set that a downstream use case would consume. It measures agreement with reference annotations that may be incomplete, not real-world safety. Because empty predictions satisfy it automatically, it must be read together with EPR and recall. The encoder achieves the highest strict smishing SPR at $0.38$ and has an EPR of only $0.01$, so this result is not primarily driven by empty predictions. It also achieves the highest strict benign SPR at $0.91$, but its benign EPR is $0.81$. The benign result therefore does not show that the encoder regularly produces informative label sets.

\noindent\textbf{Model choice.} Among evaluated configurations, the encoder offers a strong tradeoff when parameter count and micro-precision are the main priorities. It comes close to the best LoRA-adapted models in micro-$F_1$ with far fewer parameters, and its fixed output vocabulary prevents out-of-taxonomy labels. Some LoRA-adapted models cover less frequent labels better, but require their full 3.8B--9B-parameter base models at inference, compared with 110M parameters for the encoder. 

\noindent\textbf{Application of SMSPsych.} The mapped labels could support user-facing explanations of smishing messages. One possible approach would assemble an explanation deterministically from fixed clauses, with one clause for each predicted label. Such an explanation would be faithful to the predicted labels but correct only when those labels are correct. An unsupported label would add an unsupported clause, while a missed label would omit a mechanism. This dependence motivates our focus on precision and SPR. Developing such explanation-based pipeline and evaluating them with end-users are left to future work.

\noindent\textbf{Limitations.}
This study has several limitations. \textit{First,} reference annotations were finalized by a single reviewer without %, and 
inter-annotator agreement assessment. Thus, consistency across annotators remains unknown, especially for inferred PFs. Despite substantial human filtering, LLM suggestions may have influenced the reviewer, and mechanisms missed by all three models may remain unlabeled. 
\textit{Second,} the reference annotations may not capture all plausible psychological mechanisms; therefore, precision and SPR reflect agreement with the reference rather than an exhaustive ground truth. Moreover, PF labels represent factors inferred from message content rather than measured recipient responses or verified individual vulnerabilities. \textit{Third,} label-level results cover only the 25 labels meeting the corpus-frequency threshold, with some having limited support in the smishing test set; thus, certain per-label estimates may be unstable and may not generalize to the full taxonomy. \textit{Fourth,} raw LoRA generations were not retained, preventing us from distinguishing parsing failures from outputs containing no taxonomy-valid labels. This may inflate SPR and precludes reporting exact invalid-label rates. \textit{Fifth,} each primary configuration was trained using a single random seed, and cross-validation was not repeated across seeds; hence, variability due to initialization or data ordering is not quantified. \textit{Sixth,} we did not evaluate latency, memory, storage, or energy consumption on mobile hardware, so parameter count indicates only potential on-device suitability. Finally, the balanced English-language datasets from two public corpora may not reflect real-world SMS distributions or generalize across languages, regions, communication channels, or alternative psychological taxonomies.

\vspace{-1mm}
\section{Conclusion and Future Works}
\label{sec:conclusion}

This study explored automated mapping of SMS messages to the psychological techniques used by attackers and the psychological factors they target. The results show that smishing and benign messages exhibit distinct psychological patterns, although no single mechanism reliably distinguishes the two classes. LoRA adaptation consistently improved %performance
micro-$F_1$ across all five generative models, while the 110M-parameter encoder achieved competitive results despite its smaller size, offering the most favorable precision-to-size tradeoff among the evaluated configurations. The encoder also achieved the highest strict %precision 
SPR for both message classes, though benign-message %precision 
SPR was strongly influenced by empty predictions.

Overall, the findings demonstrate the feasibility of identifying and classifying psychologically informed characteristics of smishing messages using lightweight NLP models. Future work should strengthen annotation reliability through multi-annotator studies, evaluate simpler non-neural baselines such as TF-IDF with logistic regression, evaluate open-source LLMs for annotation, analyze raw model outputs, and assess latency, memory, and energy consumption on mobile devices. In addition, the psychological labels identified in this work could support explanation-based smishing alerts, whose effectiveness should be evaluated through human-subject studies.

\section*{Acknowledgment}
The authors acknowledge the supportive advise this work receives from Dr. Jesse Roberts at Tennessee Tech university and helpful feedback from the reviewers. \emph{Open-AI's GPT 5.6} model is used only for editorial purposes such as rewriting selected sentences and paragraphs to improve readability, and grammatical correctness. The authors take full responsibility of the contents. The authors also acknowledge the Research Computing and Data division at Tennessee Tech University for providing computational resources and support services through NSF award 2127188.

\begin{table}[!t]\centering\footnotesize\setlength{\tabcolsep}{5pt}

\caption{Per-label performance of the fine-tuned BERT classifier (all-label head) under 5-fold cross-validation on the full dataset. Results are shown for the 25 evaluated labels (Sup. $\ge 30$); Sup. denotes label frequency. Aggregate rows report micro and macro averages, and SPR.}
\label{tab:bert_kfold}
\resizebox{0.68\linewidth}{!}{
\begin{tabular}{lrrrr}
\toprule
Label & Sup. & P & R & $F_1$ \\
\midrule
\multicolumn{5}{l}{\textit{Techniques (PT)}} \\
pretexting & 854 & 0.92 & 0.78 & 0.85 \\
impersonation & 659 & 0.95 & 0.84 & 0.89 \\
urgency & 546 & 0.90 & 0.59 & 0.71 \\
trusted relationship & 527 & 0.85 & 0.66 & 0.74 \\
incentive and motivator & 425 & 0.94 & 0.65 & 0.77 \\
attention grabbing & 274 & 0.73 & 0.21 & 0.32 \\
affection trust & 211 & 0.86 & 0.37 & 0.52 \\
personalization & 196 & 0.62 & 0.07 & 0.12 \\
persuasion & 157 & 0.67 & 0.09 & 0.16 \\
contextualization & 128 & 0.43 & 0.02 & 0.04 \\
visual deception & 128 & 0.95 & 0.28 & 0.43 \\
loss aversion & 92 & 0.86 & 0.13 & 0.23 \\
decoy effect & 76 & 1.00 & 0.03 & 0.05 \\
quid pro quo & 33 & 0.00 & 0.00 & 0.00 \\
\midrule
\multicolumn{5}{l}{\textit{Factors (PF)}} \\
trust & 940 & 0.93 & 0.76 & 0.83 \\
fear & 478 & 0.92 & 0.70 & 0.80 \\
authority & 401 & 0.83 & 0.53 & 0.65 \\
greed & 385 & 0.95 & 0.69 & 0.80 \\
curiosity & 340 & 0.76 & 0.39 & 0.51 \\
liking & 206 & 0.71 & 0.19 & 0.30 \\
impulsivity & 87 & 1.00 & 0.01 & 0.02 \\
loneliness & 78 & 0.75 & 0.04 & 0.07 \\
sympathy & 64 & 1.00 & 0.02 & 0.03 \\
scarcity & 50 & 0.00 & 0.00 & 0.00 \\
vulnerability & 36 & 0.00 & 0.00 & 0.00 \\
\midrule
\multicolumn{5}{l}{\textit{Aggregate (pooled over all folds)}} \\
Micro & --- & 0.899 & 0.554 & 0.686 \\
Macro & --- & 0.741 & 0.322 & 0.394 \\
Safe-prediction rate & --- & \multicolumn{3}{c}{0.831} \\
\bottomrule
\end{tabular}
}
\end{table}

\vspace{-1mm}

\bibliographystyle{IEEEtran}
\vspace{-1mm}
\bibliography{reference}

\end{document}